\documentclass[letterpaper]{article} 
\usepackage{aaai2027}  
\usepackage[hyphens]{url}  
\usepackage{graphicx} 
\usepackage{natbib}  
\usepackage{caption} 
\usepackage{algorithm}
\usepackage{algorithmic}

\usepackage{booktabs}

\usepackage{amsmath}
\usepackage{amssymb}
\usepackage{microtype}
\usepackage{subcaption}
\usepackage{multirow}
\usepackage{makecell}
\usepackage{tabularx}
\usepackage{array}
\usepackage{colortbl}
\usepackage{enumitem}

\newcolumntype{C}{>{\centering\arraybackslash}X}

\title{CacheAdapter: Accelerating Diffusion Transformers via Step-Level Feature Distillation}
\author{
    Fengyuan Sun\textsuperscript{\rm 1},
    Hui Chen\textsuperscript{\rm 2}\corresponding,
    Ao Wang\textsuperscript{\rm 1},
    Dandan Zheng\textsuperscript{\rm 3}\corresponding,\\
    Jingdong Chen\textsuperscript{\rm 3},
    Jungong Han\textsuperscript{\rm 4},
    Guiguang Ding\textsuperscript{\rm 1}\corresponding
}
\affiliations{
    \textsuperscript{\rm 1}School of Software, Tsinghua University\\
    \textsuperscript{\rm 2}BNRist, Tsinghua University\\
    \textsuperscript{\rm 3}Ant Group\\
    \textsuperscript{\rm 4}Department of Automation, Tsinghua University
}

\begin{document}
\maketitle
\begin{abstract}
Diffusion Transformers (DiTs) show exceptional generation quality, but their inference latency limits practical deployment. While feature caching offers a training-free acceleration alternative, existing methods suffer from severe performance degradation due to discrepancies caused by feature reuse. In this paper, we observe that feature variations across consecutive denoising steps exhibit strong patterns. Leveraging this insight, we propose CacheAdapter, a lightweight framework that boosts baseline feature reuse by introducing a precise compensation term. Specifically, we train lightweight adapter modules via Step-Level Feature Distillation to capture the model's feature dynamics at skipped timesteps, explicitly mitigating reuse discrepancies. CacheAdapter is highly data- and compute-efficient: it trains on a small set of text prompts without requiring ground-truth images or videos, at a one-time cost of only a few GPU-hours per backbone and cache schedule. Experimental results show that CacheAdapter significantly enhances various state-of-the-art cache baselines with negligible overhead. For instance, it achieves a 5.82$\times$ acceleration on FLUX.1-dev (12B) and elevates the GenEval score from 61.4 to 64.8, while incurring a mere 0.3\% inference overhead.
\end{abstract}

\section{Introduction}

Diffusion Transformers~\citep{wan2025wan, kong2024hunyuanvideo, zheng2024open, wu2025qwen, esser2024scaling, flux2024, peebles2023scalable} have demonstrated remarkable capabilities and scalable potential in generative modeling, enabling the generation of high-fidelity images and videos. However, their high computational latency hinders practical deployment. Existing methods such as caching~\citep{ma2024deepcache, chen2024delta, liu2025reusing, selvaraju2024fora, zhao2024real}, distillation~\citep{yin2024improved, yin2024one, salimans2022progressive, luo2023latent}, and quantization~\citep{he2023ptqd, li2023q, so2023temporal, shang2023post}, have been proposed to accelerate DiTs' inference. Unfortunately, these approaches either lead to significant performance degradation or require substantial computational resources.

For training-free acceleration, existing cache-and-reuse approaches~\citep{ma2024deepcache, liu2025reusing, liu2025timestep} exploit the temporal redundancy of features to skip DiTs' forward passes by reusing previously calculated features, potentially augmented by simple heuristic rules to decide when to trigger a full forward pass. This ignores the structural discrepancies between reused and ground-truth features. As acceleration ratios increase, these cumulative errors propagate and amplify, leading to a sharp decline in generation quality.

\begin{figure}[!htb]
    \centering
    \begin{subfigure}{0.42\linewidth}
        \centering
        \includegraphics[width=\linewidth]{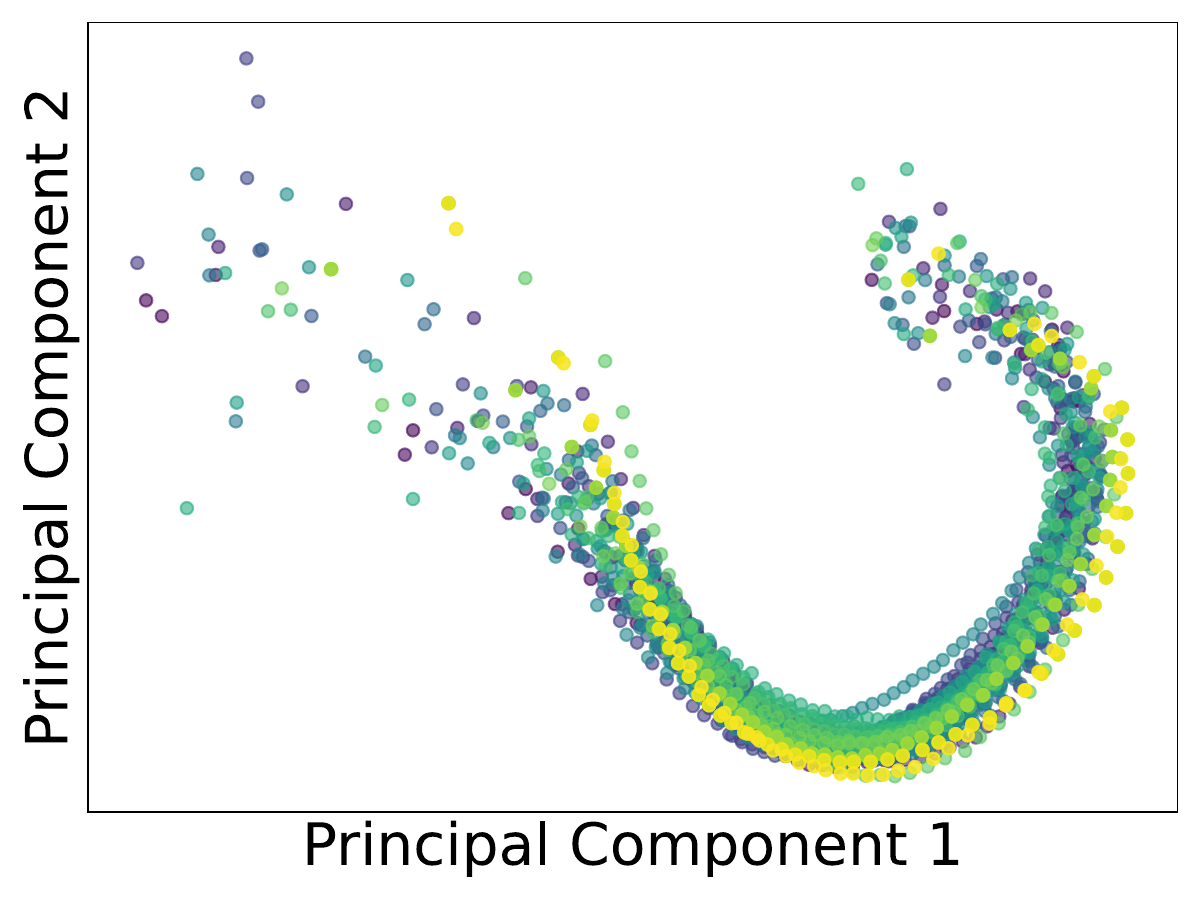}
        \caption{PCA for SD3}
        \label{fig:SD3_PCA}
    \end{subfigure}%
    \hfill
    \begin{subfigure}{0.42\linewidth}
        \centering
        \includegraphics[width=\linewidth]{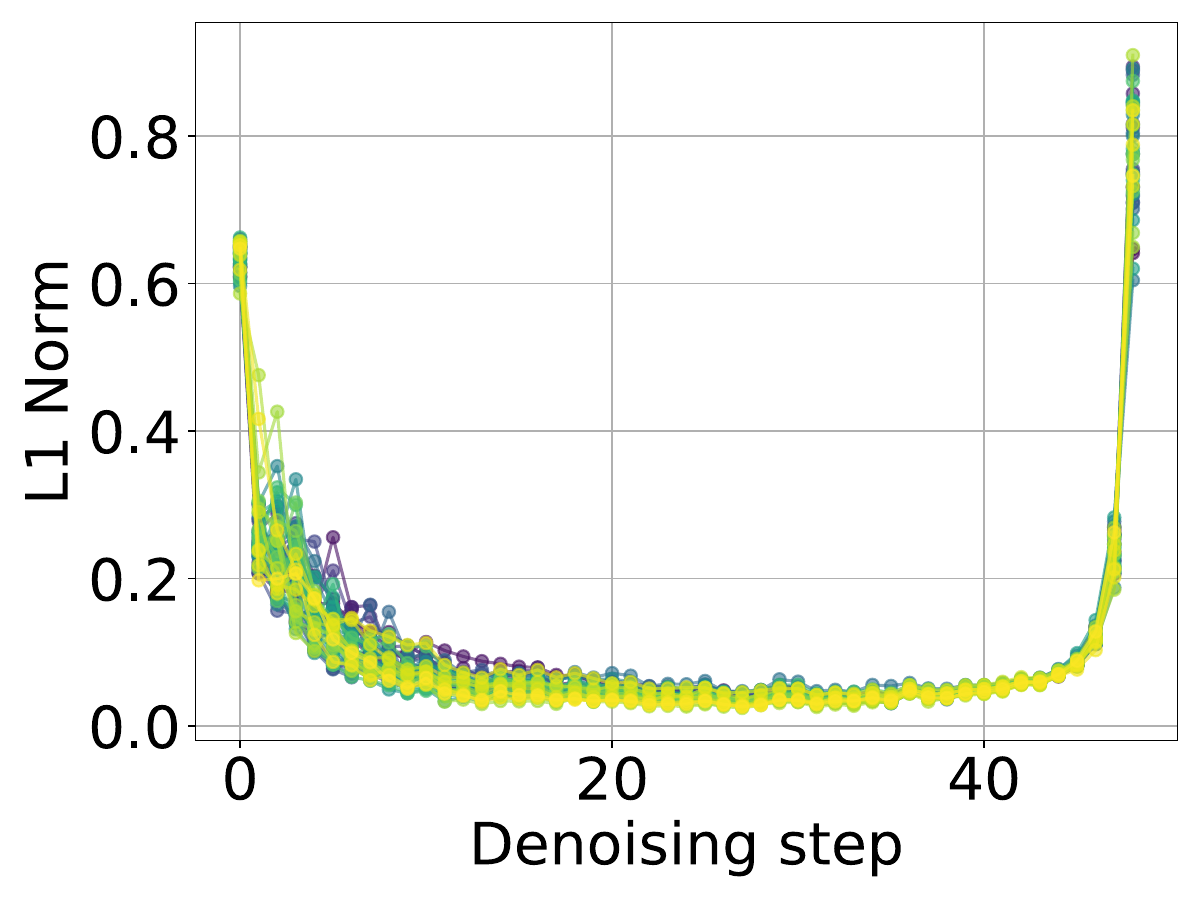}
        \caption{L1-Norm for SD3}
        \label{fig:SD3_L1Norm}
    \end{subfigure}

    \begin{subfigure}{0.42\linewidth}
        \centering
        \includegraphics[width=\linewidth]{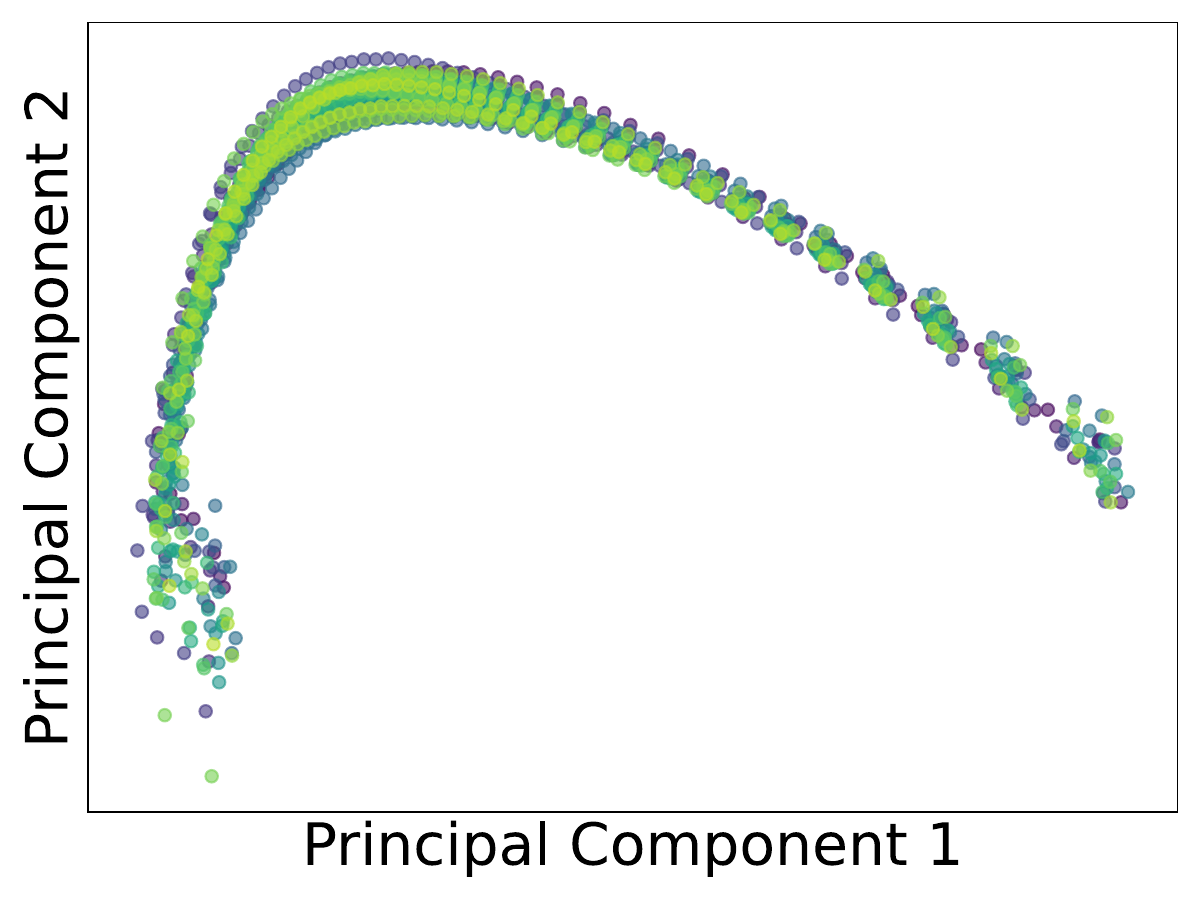}
        \caption{PCA for Wan}
        \label{fig:Wan_PCA}
    \end{subfigure}%
    \hfill
    \begin{subfigure}{0.42\linewidth}
        \centering
        \includegraphics[width=\linewidth]{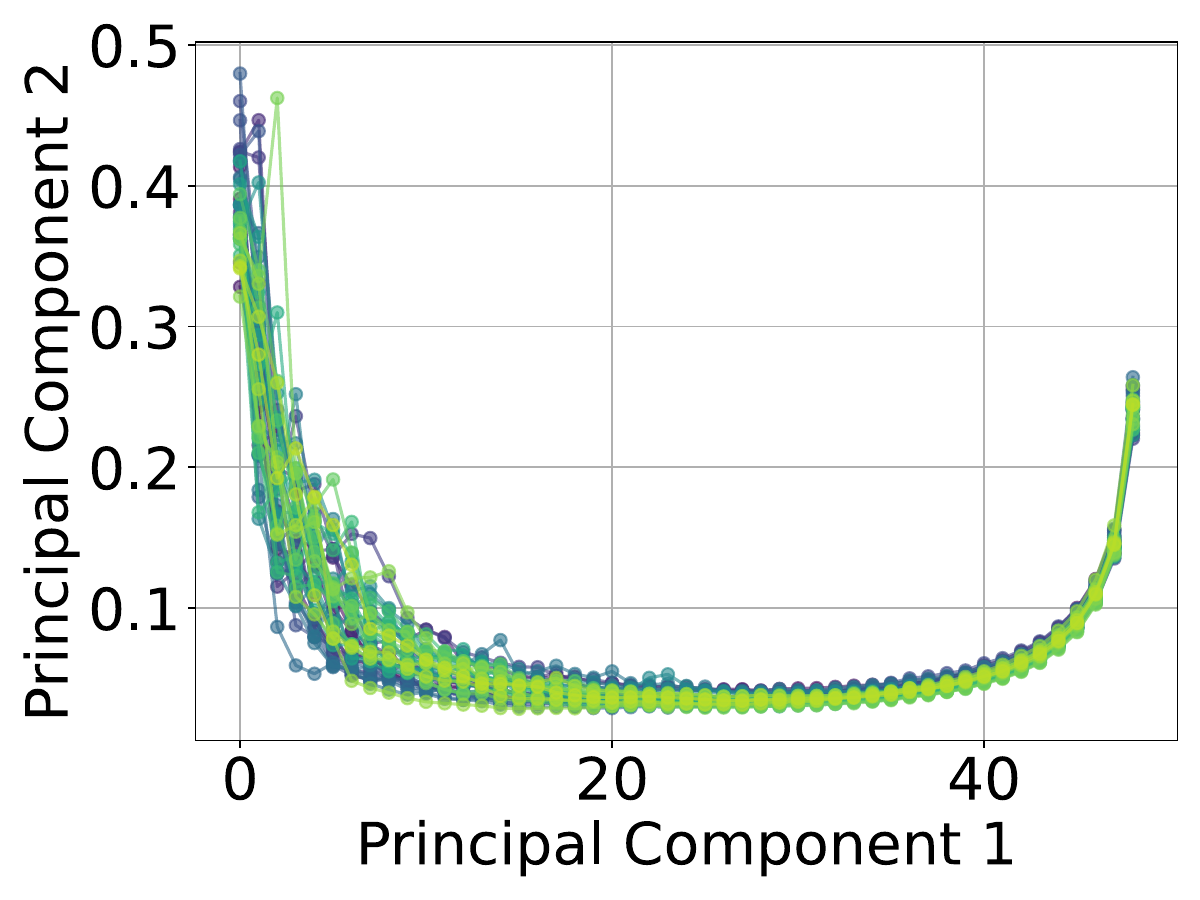}
        \caption{L1-Norm for Wan}
        \label{fig:Wan_L1Norm}
    \end{subfigure}

    \caption{PCA and L1-Norm visualizations of model output-input differences for SD3-Medium and Wan-2.1, based on 50 random prompts from PartiPrompts. Each colored curve corresponds to the feature trajectory of one individual prompt.}
    \label{fig:L1_Norm_PCA}
\end{figure}

In this paper, we observe that the evolution of intermediate features across denoising steps exhibits a highly structured low-dimensional geometry rather than arbitrary stochastic behavior. As illustrated in Fig.~\ref{fig:L1_Norm_PCA}, feature trajectories from diverse prompts consistently evolve along remarkably aligned paths in the PCA space, while their feature-difference norms follow nearly identical temporal profiles. Notably, these dynamics are highly non-uniform: variations at intermediate steps are nearly negligible, so simple reuse suffices there, whereas steps near the trajectory boundaries exhibit large, non-linear feature gaps that simple reuse or heuristic corrections cannot resolve. This manifold structure implies that feature transitions between adjacent timesteps possess strong local smoothness and low-complexity variations, making the associated approximation errors highly structured and learnable.

Motivated by this, we introduce CacheAdapter, which treats feature reuse as a step-level distillation task. Lightweight adapters learn compensation terms that align reused features with full-computation features. We further identify a sparse subset of sensitive timesteps whose correction achieves performance comparable to correcting all reuse steps, with negligible training and inference overhead.

Notably, CacheAdapter is a lightweight solution that requires no ground-truth images or videos, relying solely on a small set of text prompts, with a one-time training cost of only a few GPU-hours per backbone and cache schedule; the resulting adapters further transfer across cache-based methods without retraining. Experimental results demonstrate that our method consistently boosts various cache-and-reuse baselines, improving their generation quality with negligible inference overhead.

Our contributions are summarized as follows:
\begin{enumerate}
\item We transform the feature caching process from passive ``inertial reuse'' to an active correction paradigm, identifying that feature variations across denoising steps exhibit strong, learnable regularities.
\item We propose CacheAdapter, which leverages step-level feature distillation to learn these changing patterns, introducing a precise compensation term that explicitly resolves reuse-induced discrepancies.
\item We demonstrate that our approach is highly resource-efficient and transfers across cache-based methods, achieving state-of-the-art results on multiple DiT architectures and cache baselines without requiring ground-truth data for training.
\end{enumerate}

\section{Related Work}

\subsection{Diffusion Models}

Diffusion models~\citep{song2020denoising, nichol2021improved, ho2020denoising} have made significant advances in recent years and have gradually become the standard paradigm for image and video generation. Early works~\citep{rombach2022high, blattmann2023stable} employing the U-Net~\citep{ronneberger2015u} architecture achieved notable improvements over traditional methods~\citep{goodfellow2020generative, radford2015unsupervised, isola2017image} in image generation tasks. However, such architectures face scalability limitations, hindering their performance ceiling and practical deployment. To address this, a series of excellent generative models based on DiT architecture~\citep{chen2023pixart, esser2024scaling, kong2024hunyuanvideo, zheng2024open, wan2025wan, wu2025qwen} have substantially improved image and video generation quality, diversity, and fidelity. However, since generating high-quality images with diffusion models requires multiple denoising steps, the generation efficiency remains a key challenge to address.

\subsection{Diffusion Models Acceleration}

Existing works accelerate inference of diffusion models from various perspectives. Distillation-based methods~\citep{luo2023latent, yin2024improved} compress the multi-step denoising trajectory into few-step inference, which are computationally intensive and difficult to stabilize during training. Quantization-based approaches~\citep{he2023ptqd, shang2023post} reduce precision for efficiency, yet they often struggle with quality degradation in low-bit regimes. Cache-based methods~\citep{ma2024deepcache, liu2025reusing, liu2025timestep} speed up diffusion models by reusing intermediate features, but remain trapped by a performance ceiling: feature reuse inevitably accumulates unaddressed errors. Closest to our motivation, CacheQuant~\citep{liu2025cachequant} applies training-free, least-squares-based correction to mitigate the coupled errors arising from combining caching with quantization. However, its closed-form calibration is static and step-agnostic: it targets the interaction between the two schemes rather than the reuse error inherent to caching itself, and it neither models the step-dependent, non-linear residual gaps observed in Fig.~\ref{fig:L1_Norm_PCA} nor adapts to the model's own feature dynamics.

Building upon cache-based methods, our CacheAdapter introduces a step-level feature distillation paradigm to overcome the limitations of training-free feature reuse. In contrast to such closed-form, post-hoc calibration, CacheAdapter employs learnable, step-adaptive adapters supervised purely by self-distillation from the frozen backbone, requiring no data beyond text prompts. To the best of our knowledge, this work takes an early step toward explicitly correcting reuse-induced caching errors with learnable modules, moving beyond the passive ``inertial reuse'' of prior caching methods with negligible training and inference overhead.

\section{Method}

\subsection{Preliminaries}
\textbf{Denoising Diffusion Models.} Diffusion models generate images and videos through a gradual denoising process. During the forward process, we start from a real sample $x_0\sim q(x)$ and add gaussian noise to it over $T$ timesteps:

\begin{equation}
q(\mathbf{x}_t | \mathbf{x}_{t-1}) = \mathcal{N}(\mathbf{x}_t; \sqrt{\alpha_t} \mathbf{x}_{t-1}, \beta_t \mathbf{I}), \ \forall t \in \{1 \dots T\}
\end{equation}

During the reverse process, the diffusion model iteratively denoises gaussian noise through its neural network, with the conditional probability for each denoising step given by:

\begin{equation}
p_\theta(\mathbf{x}_{t-1} \mid \mathbf{x}_t) = \mathcal{N}(\mathbf{x}_{t-1}; \mu_\theta(\mathbf{x}_t, t), \Sigma_\theta(\mathbf{x}_t, t)),
\end{equation}

where $\mu_\theta$ and $\Sigma_\theta$ are mean and covariance. The model estimates the noise $\epsilon_\theta(\mathbf{x}_t, t)$ added to the original sample, from which $\mu_\theta$ is derived with $\alpha_t = 1 - \beta_t$ and $\bar{\alpha}_t = \prod_{s=1}^t \alpha_s$; this predicted noise $\epsilon_\theta$ serves as the target for the training objective.

Flow Matching (FM)~\citep{lipman2022flow} reformulates the diffusion process by learning a vector field $v_\theta(\mathbf{x}_t, t)$ that guides a probability path $\mathbf{x}_t$ between the data distribution ($t=0$) and the noise distribution ($t=1$). Specifically, given a target $\mathbf{x}_0$ and a noise sample $\mathbf{x}_1$, the probability path is typically defined as a linear interpolation: $\mathbf{x}_t = (1-t)\mathbf{x}_0 + t\mathbf{x}_1$. The model is then optimized to predict the velocity field $v_\theta$:
\begin{equation}
\mathcal{L}_{FM} = \mathbb{E}_{t, \mathbf{x}_0, \mathbf{x}_1} \left\| v_\theta(\mathbf{x}_t, t) - (\mathbf{x}_1 - \mathbf{x}_0) \right\|^2.
\end{equation}

During inference, the data is generated by solving the corresponding Ordinary Differential Equation (ODE) using numerical solvers, effectively transporting the noise back to the data manifold along a straight-line trajectory.

\textbf{Forward propagation of DiTs.} For notational simplicity, we use subscripts $t$ and $t-1$ to denote the features associated with the current and next denoising steps. At each timestep $t$, the model takes the latent $\mathbf{x}_t$ as input, which is transformed via an initial embedding layer to form the input feature $\mathbf{X}_{in_t}$. For a DiT with $L$ layers, the sequential computation through the transformer blocks is expressed as:
\begin{equation}
\mathbf{X}_{out_t} = f_L(f_{L-1}(\dots f_1(\mathbf{X}_{in_t}))),
\end{equation}
where $f_l$ denotes the $l$-th DiT block. For notational simplicity, we define $F_{\theta, t} = f_L \circ f_{L-1} \circ \dots \circ f_1$ as $\mathbf{X}_{out_t} = F_{\theta, t}(\mathbf{X}_{in_t})$.

\subsection{CacheAdapter: Adaptive Feature Correction via Step-Level Distillation}
\label{Sec:3.2}

In this section, we introduce \textbf{CacheAdapter}, a plug-and-play module that elevates feature caching from a passive, heuristic-based reuse process to an active, adaptive correction paradigm. Instead of attempting global trajectory reconstruction, we frame the mitigation of reuse-induced errors as a \textbf{step-level feature distillation} task, leveraging the frozen full-computation DiT as a teacher to guide lightweight student adapters.

\textbf{The Limitation of Heuristic Caching.} Current caching methods partition denoising timesteps into a compute set $S_{compute}$ and a reuse set $S_{reuse}$. For $t \in S_{reuse}$, these methods simply recycle intermediate features cached from previous compute steps, which can be generalized as:
\begin{equation}
\label{Eq:Reuse}
\mathbf{X}_{out_t} = \mathbf{X}_{in_t} + \mathbf{X}_{cache},
\end{equation}
where $\mathbf{X}_{cache}$ denotes the residual retained from the most recent compute step, either stored directly (e.g., FORA, TeaCache) or extrapolated from past residuals (e.g., TaylorSeer).
However, as shown in Fig.~\ref{fig:L1_Norm_PCA}, the true feature residual of a full forward pass—defined as $\Delta_t = F_{\theta, t}(\mathbf{X}_{in_t}) - \mathbf{X}_{in_t}$—exhibits non-trivial, step-dependent patterns across timesteps. Static reuse strategies blindly ignore the discrepancy between the stale $\mathbf{X}_{cache}$ and the true residual $\Delta_t$, leading to severe cumulative error propagation that degrades generation quality at high acceleration ratios.

\begin{figure}[!t]
  \centering
  \includegraphics[width=0.92\columnwidth]{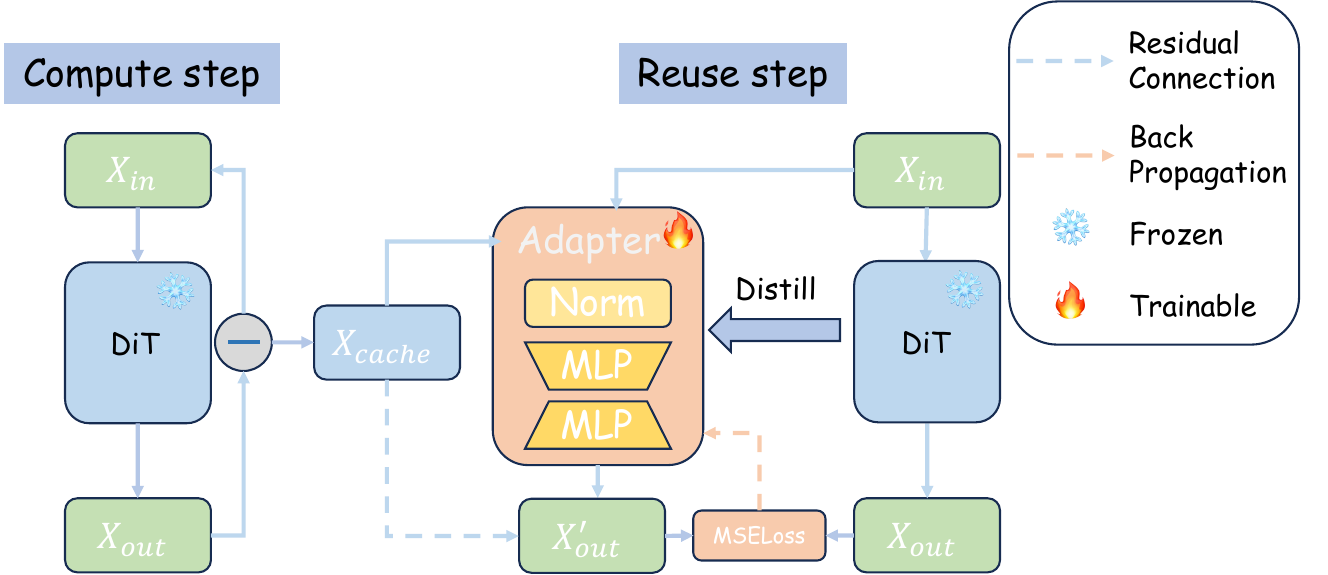}
  \caption{Training process of CacheAdapter. We freeze the DiT backbone and train lightweight adapters to bridge the gap between cached features and full-computation outputs using an MSE loss. During compute steps, features are computed and stored. For reuse steps to be corrected, CacheAdapter applies residual compensation to cached features.}
  \label{fig:pipeline}
\end{figure}

\textbf{Step-Level Distillation Formulation.} To resolve these discrepancies, CacheAdapter replaces rigid reuse with a learnable, step-wise residual compensation path. Crucially, while $\Delta_t$ varies dynamically across the denoising trajectory, we observe that these variations exhibit highly consistent and learnable regularities across different prompts. Consequently, for each $t \in S_{reuse}$, we employ a localized adapter network $\mathcal{A}_t$ to rectify the cached features. As illustrated in Fig.~\ref{fig:pipeline}, the refined denoising output $\mathbf{X}_{out_t}'$ is formulated as:
\begin{equation}
\mathbf{X}_{out_t}' = \mathbf{X}_{in_t} + \mathcal{A}_t(\mathbf{X}_{cache}).
\end{equation}

Our core objective is to distill the teacher's precise step-wise behavior into the student adapters by minimizing the discrepancy between the corrected feature $\mathbf{X}_{out_t}'$ and the ground-truth full-computation feature $F_{\theta, t}(\mathbf{X}_{in_t})$. The step-level distillation loss is defined as:

\begin{equation}
\label{Eq:DistillLoss}
\begin{aligned}
\mathcal{L}_{distill} &= \sum_{t \in S_{reuse}} \| F_{\theta, t}(\mathbf{X}_{in_t}) - \mathbf{X}_{out_t}' \|_2^2 \\
&= \sum_{t \in S_{reuse}} \| \Delta_t - \mathcal{A}_t(\mathbf{X}_{cache}) \|_2^2.
\end{aligned}
\end{equation}

As shown in Eq.~\eqref{Eq:DistillLoss}, this formulation mathematically forces each adapter to explicitly predict the missing residual discrepancy $\Delta_t$ based on the available cache. To monitor the efficacy of this alignment during training, we define and track the error reduction ratio $\mathcal{R}_t$:

\begin{equation}
\label{Eq:Ratio}
\mathcal{R}_t = \frac{\text{MSE}\big(F_{\theta, t}(\mathbf{X}_{in_t}), \mathbf{X}_{out_t}'\big)}{\text{MSE}\big(F_{\theta, t}(\mathbf{X}_{in_t}), \mathbf{X}_{out_t}\big)}.
\end{equation}

As depicted in Fig.~\ref{fig:loss_curves}, this ratio $\mathcal{R}_t$ steadily decreases from 1, confirming that adapters successfully learn to capture feature evolution patterns.

\textbf{Remark on the distillation target.} The teacher signal $F_{\theta, t}(\mathbf{X}_{in_t})$ in Eq.~\eqref{Eq:DistillLoss} is the full forward pass evaluated on the input encountered along the \emph{accelerated} trajectory, rather than the corresponding feature along the vanilla full-computation trajectory. This local formulation (i) matches the input distribution that the adapter observes at inference time, avoiding any train/test shift, and (ii) is self-contained—teacher features at all reuse steps are collected within a single accelerated sampling pass per prompt, without unrolling separate vanilla trajectories. Matching vanilla-trajectory features globally would instead couple all timesteps through the sampler, substantially increasing optimization difficulty and data-collection cost; our step-wise factorization deliberately trades exact global alignment for stability and efficiency, and empirically recovers most of the reuse-induced quality gap (Sec.~\ref{Sec:main_results}).

\textbf{Training Efficiency and Architecture.} A key advantage of this step-level distillation paradigm is its resource efficiency and optimization stability, which stems from two core design principles. 

First, conventional diffusion distillation~\citep{luo2023latent, yin2024one} learns a highly non-linear mapping from many denoising steps to a few, which can be difficult to optimize. CacheAdapter instead decomposes this task into independent, localized corrections at skipped steps, simplifying optimization.

Second, each adapter uses two MLP layers with layer pre-normalization and a residual connection, inspired by LoRA~\citep{hu2022lora} (Fig.~\ref{fig:pipeline}). We initialize the final linear layer to zero, so the adapter initially implements the identity mapping $\mathcal{A}_t(\mathbf{X}_{cache}) = \mathbf{X}_{cache}$. Thus, the initial model exactly recovers residual reuse in Eq.~\eqref{Eq:Reuse}, with $\mathbf{X}_{out_t}' = \mathbf{X}_{out_t}$ and $\mathcal{R}_t=1$. Training then progressively learns residual compensation while preserving a stable initialization.

\subsection{Step-Wise Sensitivity Analysis: Distilling Sparse Critical Steps Is Enough}
\label{Sec:step_selection}

Training an adapter at every skipped step would increase overhead. However, feature dynamics are highly non-uniform (Fig.~\ref{fig:L1_Norm_PCA}): intermediate denoising steps have similar features and small reuse errors, whereas boundary steps exhibit larger variations. This motivates distilling only a sparse subset of sensitive reuse steps to correct the dominant errors.

Based on this insight, we further propose a data-driven \textbf{step-wise sensitivity analysis} to quantitatively examine the error contribution of each individual reuse step. To measure the localized discrepancy introduced at step $t$, we evaluate how a single-step full forward pass alters the final generation output compared to the baseline caching schedule. Specifically, we define the output generated under the standard caching strategy (where feature reusing is applied to the complete set $S_{reuse}$) as the baseline reference. For a targeted step $t \in S_{reuse}$, we construct a perturbed reuse schedule $S_{reuse} \setminus \{t\}$, wherein feature caching at step $t$ is disabled and replaced by a full DiT forward pass. The sensitivity $e_t$ of step $t$ is then quantified by:
\begin{equation}
\label{Eq:Sensitivity}
\begin{aligned}
e_t = \mathbb{E}_{\mathcal{C}_i \sim \mathcal{D}_{calib}} \big\| &\text{Denoise}(F_\theta, \mathcal{C}_i, S_{reuse}) \\
- &\text{Denoise}(F_\theta, \mathcal{C}_i, S_{reuse} \setminus \{t\}) \big\|_1,
\end{aligned}
\end{equation}
where $\mathcal{D}_{calib}$ denotes a small calibration set consisting of a few representative prompts, and $\text{Denoise}(F_\theta, \mathcal{C}_i, S)$ executes the entire sampling process to produce the final output $\mathbf{X}_{out}$ according to the specified caching schedule $S$. 

By sweeping through all $t \in S_{reuse}$, Eq.~\eqref{Eq:Sensitivity} successfully decouples the complex trajectory dynamics, exposing the hidden bottlenecks where errors propagate most aggressively. Given a training budget $k$, we select top-$k$ most sensitive timesteps to form our optimized target set $S^* \subseteq S_{reuse}$, and subsequently restrict the deployment of CacheAdapter solely to these critical steps. The comprehensive selection pipeline is structured in Alg.~\ref{alg:selection_algorithm}. This selection is a one-time, prompt-only procedure that requires $N \cdot |S_{reuse}|$ full denoising passes—a few hundred runs for a 50-step schedule with $N{=}10$—which is below the cost of a single training epoch (500 prompts) and thus adds negligibly to the overall budget.

\begin{algorithm}[t]
    \caption{Step Selection Algorithm}
    \label{alg:selection_algorithm}
    \begin{algorithmic}
        \STATE \textbf{Input:} Calibration prompt dataset $\mathcal{D}_{calib} = \{\mathcal{C}_i\}_{i=1}^N$, $S_{reuse}$, budget $k$, DiT model $F_\theta$
        \STATE \textbf{Output:} Selected reuse steps $S^*$
        
        \STATE $E_t \gets 0, \quad \forall t \in S_{reuse}$
        
        \FOR{$i = 1$ \TO $N$}
            \STATE $\mathbf{X}_{\text{ref}} \gets \text{Denoise}(F_\theta, \mathcal{C}_i, S_{reuse})$
            \FOR{each $t \in S_{reuse}$}
                \STATE $\mathbf{X}^{(t)} \gets \text{Denoise}(F_\theta, \mathcal{C}_i, S_{reuse} \setminus \{t\})$
                \STATE $E_t \gets E_t + \left\| \mathbf{X}_{\text{ref}} - \mathbf{X}^{(t)} \right\|_1$
            \ENDFOR
        \ENDFOR
        
        \STATE $S^* \gets \text{argTop-k}_{t \in S_{reuse}} \{ E_t / N \}$
        
        \STATE \textbf{return} $S^*$
    \end{algorithmic}
\end{algorithm}

\section{Experiments}
\subsection{Settings}

\begin{table*}[t!]
\centering
\small
\setlength{\tabcolsep}{3.5pt}

\begin{tabular}{llcccccc}
\toprule
Model & Method & Speedup & Training Time & GenEval $\uparrow$ & FID $\downarrow$ & PSNR $\uparrow$ & LPIPS $\downarrow$ \\
 & & ($\times$) & (Hours) & Score & (COCO) & (COCO) & (COCO) \\
\midrule
\multirow{14}{*}{SD3-Medium} 
& Vanilla & 1.00$\times$ & 0.0 & 72.829 & \text{---} & \text{---} & \text{---} \\
\cmidrule{2-8}
& FORA ($\mathcal{N}=5$)~\citep{selvaraju2024fora} & 4.38$\times$ & 0.0 & 65.037 & 16.71 & 12.34 & 0.6462 \\
& FORA ($\mathcal{N}=5$) + ours& 4.37$\times$ & 0.2 & \textbf{66.223} & \textbf{13.60} & \textbf{14.39} & \textbf{0.5442} \\
\cmidrule{2-8}
& FORA ($\mathcal{N}=3$) & 2.68$\times$ & 0.0 & 68.978 & 11.18 & 13.57 & 0.5137 \\
& FORA ($\mathcal{N}=3$) + ours& 2.65$\times$ & 0.4 & \textbf{70.288} & \textbf{9.90} & \textbf{14.87} & \textbf{0.4772} \\
\cmidrule{2-8}
& TeaCache-fast~\citep{liu2025timestep} & 2.84$\times$ & 0.0 & 68.930 & 11.91 & 15.65 & 0.3323 \\
& TeaCache-fast + ours& 2.81$\times$ & 0.3 & \textbf{70.499} & \textbf{10.58} & \textbf{17.04} & \textbf{0.3201} \\
\cmidrule{2-8}
& TeaCache-slow & 2.10$\times$ & 0.0 & 71.898 & 6.99 & 20.61 & 0.1866 \\
& TeaCache-slow + ours& 2.09$\times$ & 0.4 & \textbf{72.728} & \textbf{6.15} & \textbf{22.35} & \textbf{0.1713} \\
\cmidrule{2-8}
& TaylorSeer ($\mathcal{N}=6$)~\citep{liu2025reusing} & 4.54$\times$ & 0.0 & 65.273 & 10.95 & 15.13 & 0.3846 \\
& TaylorSeer ($\mathcal{N}=6$) + ours~ & 4.51$\times$ & 0.2 & \textbf{69.228} & \textbf{8.60} & \textbf{17.23} & \textbf{0.3001} \\
\cmidrule{2-8}
& TaylorSeer ($\mathcal{N}=4$) & 3.68$\times$ & 0.0 & 69.658 & 7.59 & 17.64 & 0.2675 \\
& TaylorSeer ($\mathcal{N}=4$) + ours& 3.66$\times$ & 0.3 & \textbf{71.230} & \textbf{6.82} & \textbf{18.97} & \textbf{0.2272} \\
\bottomrule
\end{tabular}
\normalsize
\caption{Quantitative results for image generation on SD3-Medium.}
\label{tab:main_results_SD3}
\end{table*}

\begin{table*}[t!]
\centering
\small
\setlength{\tabcolsep}{3.5pt}

\begin{tabular}{llcccccc}
\toprule
Model & Method & Speedup & Training Time & VBench $\uparrow$ & SSIM $\uparrow$ & PSNR $\uparrow$ & LPIPS $\downarrow$ \\
 & & ($\times$) & (Hours) & Score & (VBench) & (VBench) & (VBench) \\
\midrule
\multirow{9}{*}{HunyuanVideo} 
& Vanilla & 1.00$\times$ & 0.0 & 81.52 & \text{---} & \text{---} & \text{---} \\
\cmidrule{2-8}
& TeaCache-fast~\citep{liu2025timestep} & 5.51$\times$ & 0.0 & 77.49 & 61.05 & 16.04 & 0.4508 \\
& TeaCache-fast + ours& 5.48$\times$ & 3.6 & \textbf{79.05} & \textbf{65.87} & \textbf{18.04} & \textbf{0.3928} \\
\cmidrule{2-8}
& TeaCache-slow & 3.59$\times$ & 0.0 & 80.28 & 68.15 & 18.95 & 0.3721 \\
& TeaCache-slow + ours& 3.56$\times$ & 5.1 & \textbf{80.89} & \textbf{72.83} & \textbf{20.81} & \textbf{0.3295} \\
\cmidrule{2-8}
& TaylorSeer ($\mathcal{N}=6$)~\citep{liu2025reusing} & 5.20$\times$ & 0.0 & 78.40 & 60.66 & 16.20 & 0.4424 \\
& TaylorSeer ($\mathcal{N}=6$) + ours& 5.18$\times$ & 3.8 & \textbf{80.38} & \textbf{67.25} & \textbf{19.21} & \textbf{0.3697} \\
\cmidrule{2-8}
& TaylorSeer ($\mathcal{N}=4$) & 3.70$\times$ & 0.0 & 80.30 & 66.86 & 19.37 & 0.3721 \\
& TaylorSeer ($\mathcal{N}=4$) + ours& 3.68$\times$ & 5.0 & \textbf{81.10} & \textbf{72.54} & \textbf{21.08} & \textbf{0.3125} \\
\bottomrule
\end{tabular}
\normalsize
\caption{Quantitative results for video generation on HunyuanVideo.}
\label{tab:main_results_hunyuan}
\end{table*}

\textbf{Models and Configurations.} For image generation tasks, we use SD3-Medium~\citep{esser2024scaling} and FLUX.1-dev~\citep{flux2024}. For video generation tasks, we use Wan-2.1~\citep{wan2025wan} and HunyuanVideo~\citep{kong2024hunyuanvideo}. All training and evaluation processes are carried out on 8 NVIDIA H20-3e GPUs. All reported speedup ratios are end-to-end wall-clock generation latencies measured relative to the vanilla model under identical inference settings on the same hardware. For the two MLPs in adapters, as shown in Fig.~\ref{fig:pipeline}, we refer to them as $MLP_A$ and $MLP_B$ based on the computational order. In line with the design in LoRA~\citep{hu2022lora}, we apply normal initialization to $MLP_A$ and zero initialization to $MLP_B$ to preserve the invariance of the forward pass before training begins. For image generation, we randomly sample 500 prompts for training and 10 for calibration from PartiPrompts~\citep{yu2022scaling}. Similarly, for video tasks, 500 training and 10 calibration prompts are selected from VideoBench~\citep{han2025video}. We strictly ensure that there is no overlap between these sets and the prompts used for final evaluation. All models use 50 inference steps. Images are generated at $1024\times1024$; Wan-2.1 and HunyuanVideo generate 81 frames at $480\times832$ and 129 frames at $720\times1280$, respectively. Guidance scales are 5.0, 3.5, 5.0, and 6.0 for SD3, FLUX, Wan, and HunyuanVideo; flow shifts are 3.0, 3.0, 3.0, and 7.0.

The learning rates are set to $8 \times 10^{-6}$ for SD3-Medium and FLUX.1-dev, and $2 \times 10^{-7}$ for Wan-2.1 and HunyuanVideo. For image generation models (SD3-Medium and FLUX.1-dev), the number of training epochs is set to 4, while for video generation models (Wan-2.1 and HunyuanVideo), it is set to 2. For all models, the number of selected critical reuse timesteps is set to $k=4$, and we set the bottleneck dimension $r$ of the two MLPs to be equivalent to their input feature dimension.

\textbf{Baselines and Metrics.} We adopt FORA~\citep{selvaraju2024fora}, TeaCache~\citep{liu2025timestep}, and TaylorSeer~\citep{liu2025reusing} as baselines for image generation, and TeaCache and TaylorSeer for video generation. For image generation, we evaluate performance on GenEval~\citep{ghosh2023geneval} and key metrics, including FID, PSNR, and LPIPS, on the MSCOCO-2017 validation set. Here, FID is computed against ground-truth validation images, while PSNR and LPIPS measure per-sample fidelity to the vanilla model's outputs under identical prompts and seeds. As FID estimates exhibit non-trivial variance at this sample scale, we regard GenEval and the fidelity metrics as the primary evidence, with FID as a secondary indicator. For video generation, we report VBench~\citep{huang2024vbench} overall scores along with PSNR, LPIPS, and SSIM. We use TaylorSeer order $\mathcal{O}=4$. GenEval uses four images per prompt (seeds 0--3), and VBench uses five videos per prompt (seeds 0--4).

\subsection{Main Results}
\label{Sec:main_results}
Main results on SD3-Medium and HunyuanVideo are summarized in Tab.~\ref{tab:main_results_SD3} and Tab.~\ref{tab:main_results_hunyuan}, respectively. On Wan-2.1 with TaylorSeer ($\mathcal{N}=6$), CacheAdapter raises VBench from 77.40 to 78.86 while retaining a $5.46\times$ speedup (baseline: $5.49\times$). Training time refers to wall-clock hours on 8 NVIDIA H20-3e GPUs, whereas the training cost in Tab.~\ref{tab:main_comparison} is reported in accumulated GPU-hours.

We apply CacheAdapter to several cache-based methods. For TeaCache~\citep{liu2025timestep}, we apply two different acceleration ratios: TeaCache-slow and TeaCache-fast. For TaylorSeer~\citep{liu2025reusing} and FORA~\citep{selvaraju2024fora}, we set different cache thresholds to get different acceleration ratios. Specifically, since TeaCache is an adaptive cache scheme, we record its most frequent reuse steps on the calibration set and fix them before applying CacheAdapter. When integrated into TaylorSeer, our method significantly boosts performance across diverse architectures. On TaylorSeer, a state-of-the-art cache-based method, for FLUX.1-dev, GenEval score increases from 61.4 to 64.8 and from 64.1 to 66.9 (even surpassing the vanilla score of 66.6) with a negligible inference overhead of only 0.3\% and 0.4\%, respectively. Similarly, on HunyuanVideo, VBench score improves from 78.4 to 80.4 and 80.3 to 81.1 (compared to 81.5 for vanilla), requiring merely 0.4\% and 0.5\% additional inference cost, respectively. This demonstrates that our approach recovers a substantial portion of the performance gap relative to the vanilla model—although a residual gap remains at aggressive acceleration ratios—while the added computational cost remains practically negligible.

\subsection{Analysis and Ablation Studies}
In this section, we present our core evaluations and ablation studies.

\begin{table*}[!t]
\centering
\small
\setlength{\tabcolsep}{4pt}

\begin{tabular}{lcccc}
\toprule
\textbf{Metric} & \textbf{SD3} & \textbf{FLUX.1-dev} & \textbf{Wan-2.1} & \textbf{HunyuanVideo} \\
\midrule
Params & 18.9M & 75.5M & 18.9M & 75.5M \\
Param Ratio & 0.9\% & 0.6\% & 1.5\% & 0.6\% \\
\midrule
Infer Mem & 21.5 GB & 32.9 GB & 19.5 GB & 33.6 GB \\
Train Mem & 24.3 GB & 35.9 GB & 23.5 GB & 38.1 GB \\
\midrule
\makecell[l]{Train FLOPs {\small (Adapters / Base)}} & $1.9 \times 10^{11}$ / $1.2 \times 10^{13}$ & $3.9 \times 10^{11}$ / $6.0 \times 10^{13}$ & $7.7 \times 10^{11}$ / $1.6 \times 10^{14}$ & $3.1 \times 10^{12}$ / $5.8 \times 10^{14}$ \\
\makecell[l]{Infer FLOPs {\small (Adapters / Base)}} & $3.1 \times 10^{11}$ / $6.2 \times 10^{14}$ & $1.2 \times 10^{12}$ / $3.0 \times 10^{15}$ & $1.2 \times 10^{13}$ / $8.3 \times 10^{15}$ & $5.0 \times 10^{13}$ / $2.9 \times 10^{16}$ \\
\bottomrule
\end{tabular}
\normalsize
\caption{Detailed Overhead Analysis of CacheAdapter. We report the absolute parameter count, parameter ratio relative to the base model, memory usage during inference and training, and computational FLOPs comparison (our adapters versus the original DiT base) across different backbones.}
\label{tab:overhead_analysis}
\end{table*}

\begin{figure}[!t]
    \centering
    \includegraphics[width=0.9\columnwidth]{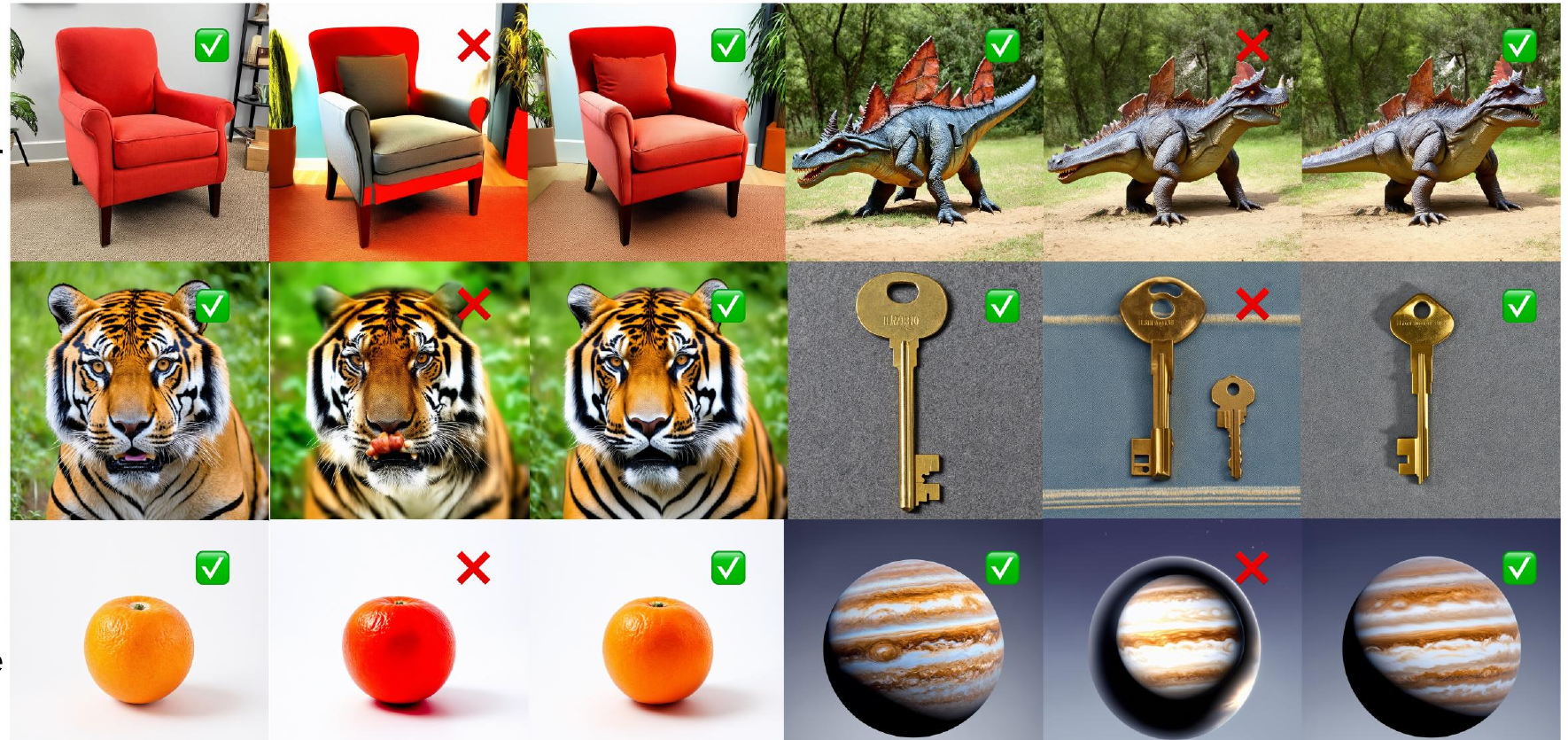}
    \caption{Examples of CacheAdapter. The images were generated by SD3-Medium, with prompts from PartiPrompts.}
    \label{fig:vis_images}
\end{figure}

\begin{table}[!t]
\centering
\small
\setlength{\tabcolsep}{7.5pt}

\begin{tabular}{lccc}
\toprule
\textbf{Method} & GenEval $\uparrow$ & Speedup $\uparrow$ & Cost $\downarrow$ \\
\midrule
Vanilla & 72.829 & $1.00\times$ & 0.0 \\
DMD2 & 69.967 & $8.61\times$ & $>$4000 \\
\midrule
Glance & 65.018 & $4.48\times$ & \textbf{0.4} \\
SVDQuant & 68.295 & $3.27\times$ & --- \\
\textbf{Ours (+ TaylorSeer)} & \textbf{69.228} & \textbf{4.51$\times$} & 1.5 \\
\bottomrule
\end{tabular}
\normalsize
\caption{Quantitative Comparison with Other Acceleration methods on SD3-Medium. We report GenEval scores, acceleration ratios (Speedup), and training costs (measured in H20 GPU hours). Bold marks our method and the lowest training cost among the compared approaches.}
\label{tab:main_comparison}
\end{table}

\textbf{Comprehensive Evaluation with Other Acceleration Methods.} As shown in Tab.~\ref{tab:main_comparison}, we compare our method against distillation and quantization methods on SD3-Medium. Trajectory distillation occupies a different operating point: DMD2~\citep{yin2024one, yin2024improved} attains both a higher speedup ($8.61\times$) and a slightly higher GenEval score (69.967) than ours, but its training cost exceeds 4{,}000 GPU-hours—over three orders of magnitude more than CacheAdapter (1.5 GPU-hours)—and it rewrites the base model's weights, whereas our adapters keep the backbone frozen and can be attached to any cache-based schedule. On the other hand, while Glance~\citep{dong2025glance} operates at a training budget of the same order of magnitude as ours and SVDQuant~\citep{li2024svdquant} requires no gradient-based training, our method achieves a much better generation quality at comparable speedups. These results position CacheAdapter at a favorable quality--cost trade-off, recovering near-distillation-level quality at a tiny fraction of its training budget; it is also orthogonal to quantization and could in principle be combined with it. For all compared methods, we follow official experimental settings. For DMD2, we distilled a 4-step model following its official settings~\citep{yin2024improved}.

\textbf{Visualization.} We provided examples of CacheAdapter in Fig.~\ref{fig:vis_images}. At high compression ratios, existing cache-based methods produce distorted shapes, nonsensical details, or mismatched content that ignores the prompt. CacheAdapter fixes these issues, enabling DiTs to generate clear, logical, and prompt-accurate images.

\begin{figure}[!htb]
    \centering
    \begin{subfigure}{0.44\linewidth}
        \centering
        \includegraphics[width=\linewidth]{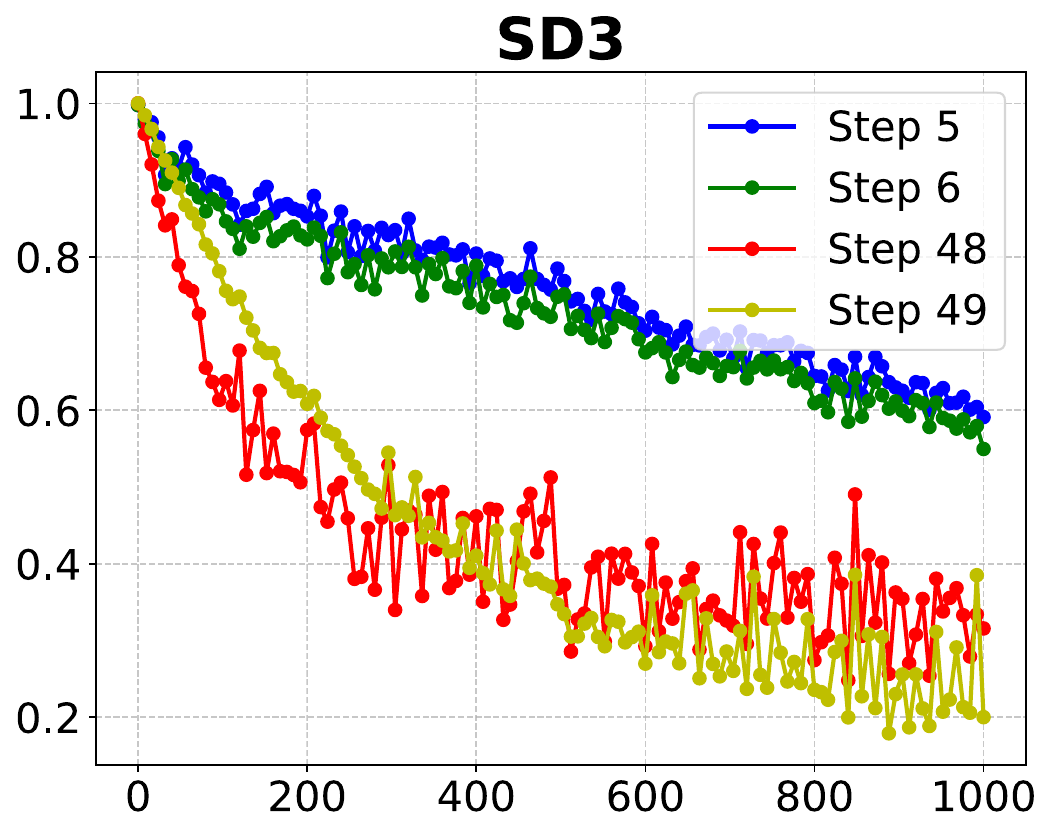}
        \caption{SD3-Medium}
    \end{subfigure}%
    \hfill
    \begin{subfigure}{0.44\linewidth}
        \centering
        \includegraphics[width=\linewidth]{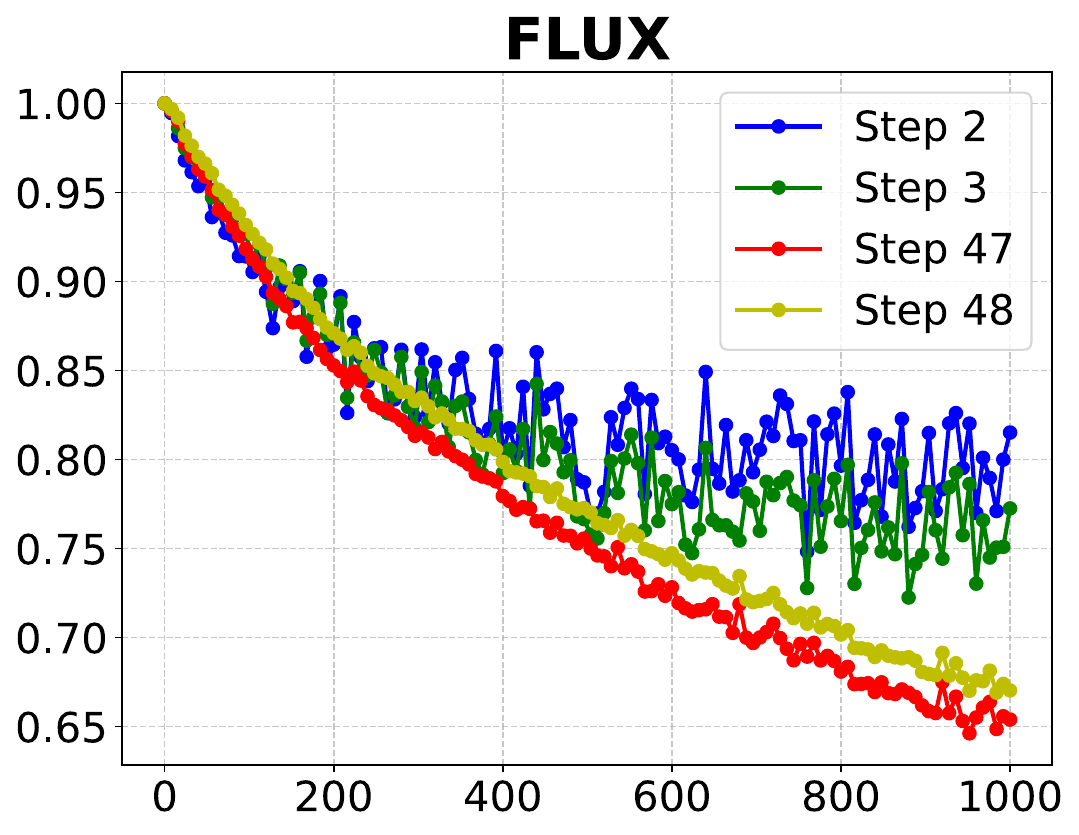}
        \caption{FLUX.1-dev}
    \end{subfigure}

    \begin{subfigure}{0.44\linewidth}
        \centering
        \includegraphics[width=\linewidth]{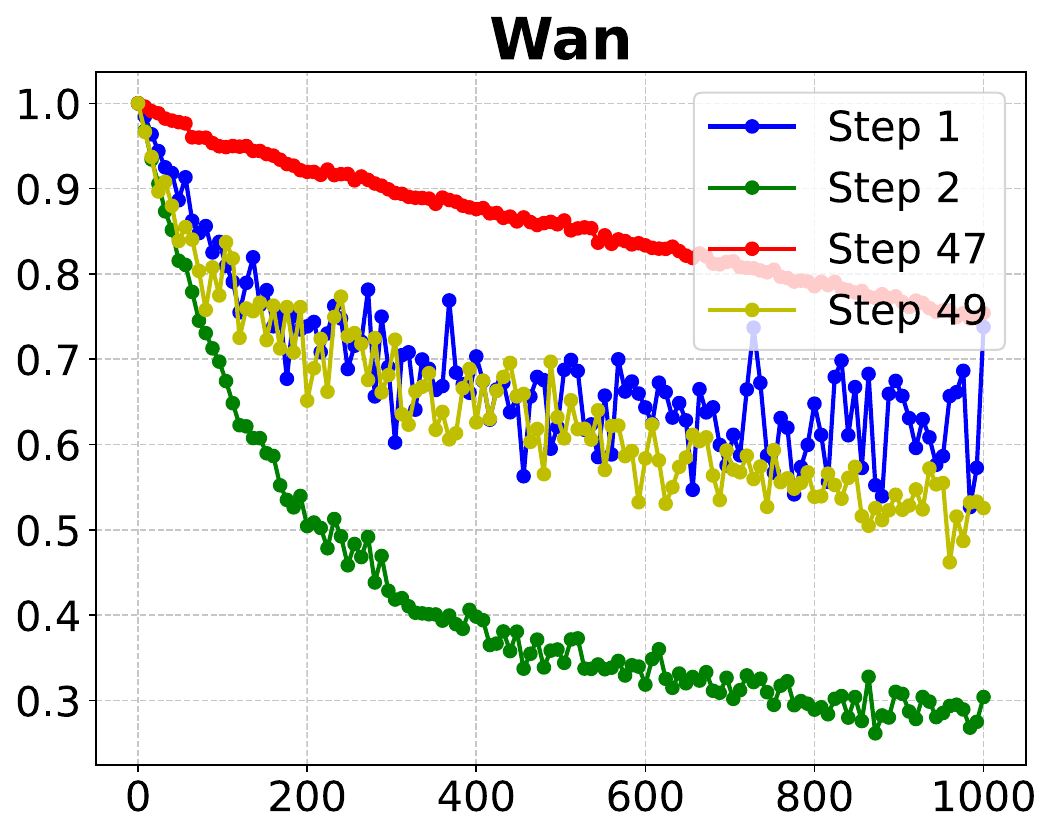}
        \caption{Wan-2.1}
    \end{subfigure}%
    \hfill
    \begin{subfigure}{0.44\linewidth}
        \centering
        \includegraphics[width=\linewidth]{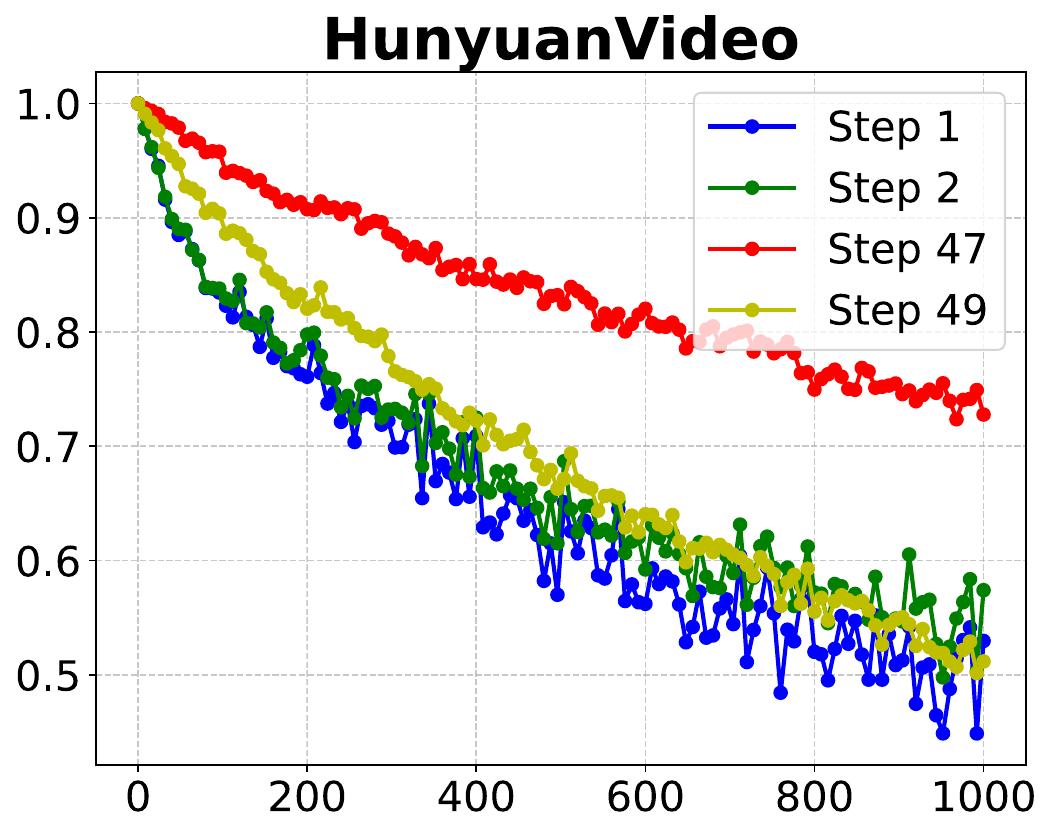}
        \caption{HunyuanVideo}
    \end{subfigure}
    \caption{Evolution of the error reduction ratio $\mathcal{R}_t$ (Eq.~\eqref{Eq:Ratio}) across different DiT models. The steady decay from 1 quantitatively demonstrates that our step-level distillation effectively mitigates feature caching errors as training progresses.}
    \label{fig:loss_curves}
\end{figure}

\textbf{Convergence Analysis of step-wise distillation.} We track the error reduction ratio $\mathcal{R}_t$ (Eq.~\eqref{Eq:Ratio}) under the TaylorSeer ($\mathcal{N}=6$) baseline in Fig.~\ref{fig:loss_curves}. Driven by our zero-initialization, $\mathcal{R}_t$ strictly starts at $1.0$ across all timesteps, guaranteeing training stability. As training progresses, $\mathcal{R}_t$ monotonically decays below $1.0$ for all curves, directly validating the steady convergence of our step-wise residual compensation. 

Although final convergence bounds vary by step due to uneven residual fitting difficulty across the trajectory (e.g., below $0.3$ at step 49 but around $0.7$ at step 47 for Wan-2.1), the universal fact that $\mathcal{R}_t < 1.0$ proves that CacheAdapter forces the accelerated sampling trajectory to closely approximate the vanilla full-computation baseline. We note that the converged value of $\mathcal{R}_t$ reflects the per-step \emph{fitting difficulty} of the residual gap, which is distinct from the step's \emph{sensitivity} to the final output measured in Sec.~\ref{Sec:step_selection}; investigating the converged $\mathcal{R}_t$ as a low-cost proxy for sensitivity-based step selection is an interesting direction for future work.

\textbf{Detailed Parameter and Computational Overhead.} As shown in Tab.~\ref{tab:overhead_analysis}, CacheAdapter adds minimal parameters (0.6\%--1.5\%) and marginal FLOPs relative to the base DiTs, demonstrating nearly negligible computational burdens.

\textbf{Ablation study on the impact of trainable adapters.}  Our method first casts the caching process of critical steps into the unified end-to-end residual-reuse formulation of Eq.~\eqref{Eq:Reuse}, and then inserts adapters for error correction. Tab.~\ref{tab:ablation_trainable_adapters} ablates this design on SD3-Medium, where the ``w.o.adapters'' variant adopts this residual-reuse formulation without any trainable module; since the original baselines cache features at their own granularities (e.g., layer-wise for FORA), its scores may differ marginally from the original baselines. Without trainable adapters, performance shows no improvement over the original cache-based methods, whereas adding them yields significant gains, demonstrating the effectiveness of our approach.

\begin{table}[!t]
\centering
\small

\begin{tabular}{lc}
\toprule
\textbf{Method} & \textbf{GenEval Score} \\
\midrule
FORA($\mathcal{N}=5$) & 65.037 \\
FORA($\mathcal{N}=5$)+ours/w.o.adapters & 64.784 \\
FORA($\mathcal{N}=5$)+ours/w.adapters & \textbf{66.223} \\
\midrule
TeaCache-fast & 68.930 \\
TeaCache-fast+ours/w.o.adapters & 68.902 \\
TeaCache-fast+ours/w.adapters & \textbf{70.499} \\
\midrule
TaylorSeer($\mathcal{N}=6$) & 65.273 \\
TaylorSeer($\mathcal{N}=6$)+ours/w.o.adapters & 64.961 \\
TaylorSeer($\mathcal{N}=6$)+ours/w.adapters & \textbf{69.228} \\
\bottomrule
\end{tabular}
\normalsize
\caption{Ablation study on trainable adapters. We conduct experiments on SD3-Medium, under different cache-based settings.}
\label{tab:ablation_trainable_adapters}
\end{table}

\textbf{Ablation Study on Timestep Selection.} As discussed in Sec.~\ref{Sec:step_selection}, CacheAdapter identifies and corrects a sparse subset of sensitive denoising steps based on their impact on the final outputs. To validate this strategy, we conduct an ablation study under TaylorSeer ($\mathcal{N}=6$), comparing our approach against selecting the least sensitive steps as well as all reuse steps. As reported in Tab.~\ref{tab:ablation_layer_selection}, correcting the least sensitive steps yields little improvement over the uncorrected baseline, while our method matches all-step correction at a fraction of the training cost, highlighting the effectiveness of our step-selection mechanism.

\begin{table}[!t]
\centering
\small
\setlength{\tabcolsep}{4pt}

\begin{tabularx}{\columnwidth}{lCCCC}
\toprule
\multirow{2.5}{*}{\textbf{Selection}} & \multicolumn{2}{c}{\textbf{SD3}} & \multicolumn{2}{c}{\textbf{FLUX}} \\
\cmidrule(r){2-3} \cmidrule(l){4-5}
& GenEval Score $\uparrow$ & Training Time (hrs) $\downarrow$ & GenEval Score $\uparrow$ & Training Time (hrs) $\downarrow$ \\
\midrule
All steps & \textbf{69.573} & 0.8 & \textbf{64.839} & 1.7 \\
Least-Sensitive & 65.055 & \textbf{0.2} & 61.981 & \textbf{0.6} \\
\textbf{Sensitive} & 69.228 & \textbf{0.2} & 64.824 & \textbf{0.6} \\
\bottomrule
\end{tabularx}
\normalsize
\caption{Ablation Study on Step Selection Strategies. We compare selecting all steps (\textit{All}), most sensitive steps via our algorithm (\textit{Sensitive}), and non-critical steps (\textit{Least-Sensitive}). Experiments are conducted under TaylorSeer$(\mathcal{N}=6$) settings.}
\label{tab:ablation_layer_selection}
\end{table}

\textbf{Mechanism Analysis of the Selection Process.} We execute the calibration process on FLUX.1-dev using 100 random prompts across FORA ($\mathcal{N}=5$), TeaCache-fast, and TaylorSeer ($\mathcal{N}=5$) settings to encompass all available timesteps. Most intermediate denoising steps are rarely selected, while the most frequently sampled and highly sensitive steps cluster at the very beginning and the tail end of the generative trajectory. This concentration aligns with the ``U-shape'' feature dynamics observed in Fig.~\ref{fig:L1_Norm_PCA}, providing a strong justification for our sparse rectification strategy.

\textbf{Ablation study on selection of training data.} Our method is also \textbf{insensitive to training data selection}: training on 500 random PartiPrompts prompts (out-of-domain) remains comparable to in-domain training across all metrics, confirming that our method captures general feature-transition patterns rather than overfitting.

\textbf{Transferability across Cache-Based Methods.} Adapters trained on one cache-based method transfer to others with minimal degradation, enabling plug-and-play use across acceleration frameworks without retraining.

\section{Conclusion}
In this paper, we present \textbf{CacheAdapter}, a lightweight framework that mitigates feature caching errors in accelerated DiT inference via step-wise feature distillation on a sparse subset of sensitive denoising steps. Experiments across multiple DiT models show that our method effectively restores generation quality with negligible cost. CacheAdapter is not entirely training-free: the adapters require a few hours of training per DiT model and must be re-trained when the backbone, sampling schedule, or cache granularity changes, although they transfer across cache-based methods without retraining. Developing zero-shot adapters that generalize across backbones, schedules, and cache-based methods is a promising future direction.

\section*{Acknowledgments}
This work was supported by National Natural Science Foundation of China (Nos. 62525103, 624B2082) and Beijing Natural Science Foundation (L247026). This work was also supported by Ant Group.

\bibliography{custom}

\end{document}